\documentclass[10pt,journal,twoside,web]{ieeecolor}
\usepackage{generic}
\usepackage{cite,amsmath,amssymb,amsfonts,graphicx,booktabs,multirow,makecell,array,tabularx}
\usepackage[hidelinks]{hyperref}
\providecommand{\refname}{References}

\begin{document}
\bstctlcite{tmi-reference-style}
\title{MedITRP: Medical Image-Tabular Role-Conditioned Prompting with Biomedical Vision-Language Models}
\author{Yuxuan~Wu, Yusong~Xiao, Jiuyang~Su, Li~Xiao, and Yu-Ping Wang%
\thanks{This work was supported in part by the National
Natural Science Foundation of China under Grants
62202442 and 62401535.
\textit{(Corresponding author: Li Xiao.)}}%
\thanks{Yuxuan Wu, Yusong Xiao, Jiuyang Su, and Li Xiao
are with the MoE Key Laboratory of Brain-Inspired
Intelligence Perception and Cognition, University of
Science and Technology of China, Hefei 230052, China
(e-mail: yxwu1120@mail.ustc.edu.cn;
ysxiao@mail.ustc.edu.cn;
dj208055448@mail.ustc.edu.cn;
xiaoli11@ustc.edu.cn).}%
\thanks{Yu-Ping Wang is with the Department of Biomedical Engineering, Tulane University, New Orleans, LA 70118, USA (e-mail: wyp@tulane.edu).}
\endgraf}
\maketitle
\begin{abstract}
Adapting vision-language models to medical image-tabular classification remains challenging, as conventional textualization may underutilize the inherent semantic structure of clinical metadata. Moreover, enforcing complete cross-modal alignment may suppress modality-specific evidence due to the partial correspondence between medical images and clinical metadata. To address these challenges, we propose a role-conditioned prompting framework for adapting frozen biomedical vision-language models to medical image-tabular learning. Specifically, we introduce grouped structured caption construction, which incorporates group-level semantic guidance into field-value verbalization to facilitate the preservation and exploitation of the inherent structure of clinical metadata. We further develop role-conditioned prompt adaptation, where prompts are dynamically generated according to modality, representation role, and encoder layer to explicitly establish role-specific encoding pathways and promote the differentiation of shared and modality-specific representations. Finally, we propose a complementary evidence integration module that leverages the aggregated shared representation to guide the adaptive fusion of modality-specific information. Extensive experiments on four medical image-tabular tasks show that the proposed framework achieves the highest mean performance among the evaluated unimodal and multimodal methods.
\end{abstract}
\begin{IEEEkeywords}
Clinical metadata, medical image classification, multimodal learning, prompt learning, vision-language models.
\end{IEEEkeywords}

\section{Introduction}

Medical images provide rich anatomical and morphological information, yet subtle imaging findings and overlapping imaging phenotypes across diseases can complicate image-based diagnosis~\cite{pacheco2020clinical}. Structured clinical metadata complement medical images by providing nonvisual patient information, such as medical history and demographic characteristics, as well as explicit descriptions of clinically assessed lesion attributes~\cite{hager2023mmcl,vo2025fvlm,nguyen2024climat}. Integrating these complementary sources through medical image-tabular learning can facilitate more comprehensive patient characterization and improve diagnostic classification.

Existing medical image-tabular methods typically encode clinical metadata as numerical features, categorical embeddings, or field-level tokens~\cite{polsterl2021daft,du2024tip,kim2026multimodalpfn}. Although these representations retain field identities and values, they do not inherently leverage the biomedical knowledge encoded in pretrained language models. To bridge this gap, recent studies have explored converting tabular records into natural-language descriptions to leverage pretrained language models~\cite{dinh2022lift,radford2021clip,hegselmann2023tabllm}, which makes textualization a natural interface for incorporating clinical metadata into biomedical vision-language models (VLMs)~\cite{zhang2025biomedclip}. However, whereas natural-language descriptions convey semantic relationships through syntax and linguistic context, the interpretation of clinical metadata depends on both individual field-value associations and the underlying semantic organization of clinical variables~\cite{yin2020tabert,herzig2020tapas,fu2026citab}. For example, lesion location and diameters jointly characterize the anatomical site and size of a lesion, while itching, bleeding, and recent lesion growth describe different aspects of its clinical presentation~\cite{pacheco2020padufes20,ou2022mmfnet}. Direct field-value verbalization may underutilize such structural information. Rather than treating clinical attributes as flat sequences or isolated columns, we use large language models (LLMs) to organize related variables into semantic groups and introduce learnable group tokens to structure the textualized metadata for pretrained text encoders.

Medical images and clinical metadata exhibit partial semantic overlap, encompassing both shared and modality-specific diagnostic information~\cite{liang2023quantifying,du2025stil}. For instance, in mammographic lesion classification, mass shape and margin characteristics may be reflected in both imaging findings and structured clinical descriptions, whereas fine-grained spatial and textural patterns are primarily conveyed by the images, and clinical metadata provide complementary nonvisual information such as patient age and medical history. Such partial semantic overlap poses a challenge to the adaptation of pretrained VLMs, as cross-modal alignment of global representations may suppress modality-specific diagnostic cues~\cite{hazarika2020misa,yao2024drfuse}. Although multimodal prompt learning enables joint adaptation of frozen image and text encoders, existing approaches do not explicitly differentiate shared and modality-specific representation roles during feature extraction~\cite{khattak2023maple}. Shared-specific learning methods address this distinction through dedicated representation learning components~\cite{hazarika2020misa,yao2024drfuse}, but when applied after frozen VLM encoding, their ability to distinguish different types of information is constrained by the information retained in the extracted features. A potential solution is to establish parallel prompted encoding pathways and encourage representation differentiation through alignment and decorrelation objectives. However, these objectives regulate the properties of the resulting representations, leaving the adaptation of intermediate feature transformations to the independent optimization of layer-wise prompts. To address this limitation, we formulate role-specific prompt adaptation as a conditional generation process rather than independently optimizing prompts for each pathway and encoder layer. Specifically, modality- and role-specific global prompts establish a shared parameterization across layers, while conditional transformations account for the joint influence of modality, representation role, and encoder depth. This design allows representation-level supervision to jointly shape prompt learning across encoder layers while maintaining the flexibility of layer-specific feature modulation, thereby providing a structured inductive bias for shared-specific representation learning within frozen VLM encoders.

In this work, we propose MedITRP, a role-conditioned prompting framework for adapting a frozen biomedical VLM to medical image-tabular classification. MedITRP first constructs grouped structured captions by augmenting field-value verbalization with LLM-derived semantic grouping and learnable group tokens. For each modality, MedITRP establishes shared and modality-specific encoding pathways, where trainable modality- and role-specific global prompts are transformed into layer-specific prompts through low-rank transformations jointly conditioned on modality, representation role, and encoder layer. Complementary alignment, decorrelation, and reconstruction objectives are further introduced to promote cross-modal agreement between shared representations, reduce intra-modal linear redundancy between representation roles, and encourage the joint reconstruction of unprompted encoder representations. Finally, we develop a complementary evidence integration module that leverages the aggregated shared representation to guide the retrieval and selective fusion of modality-specific information through cross-attention and feature-wise gating.

Our main contributions are summarized as follows:

\begin{itemize}

\item We introduce a structure-aware textualization approach that partitions clinical attributes via LLM-derived semantic grouping and inserts learnable group tokens to explicitly encode group boundaries for pretrained text encoders.

\item We develop a role-conditioned prompt adaptation mechanism that incorporates shared-specific representation learning into the layer-wise adaptation of frozen VLM encoders, with conditional prompt generation providing a structured parameterization for role-specific feature extraction.

\item A shared-guided complementary evidence integration strategy is designed to adaptively retrieve and fuse modality-specific information conditioned on the cross-modal shared representation of each sample.

\item Extensive experiments on four medical image-tabular classification tasks demonstrate that MedITRP achieves the highest mean performance among the evaluated unimodal and multimodal methods. Comprehensive ablation studies and representation analyses further investigate the contributions of the proposed design.

\end{itemize}

\begin{figure*}[t]
\centering
\includegraphics[width=\textwidth]{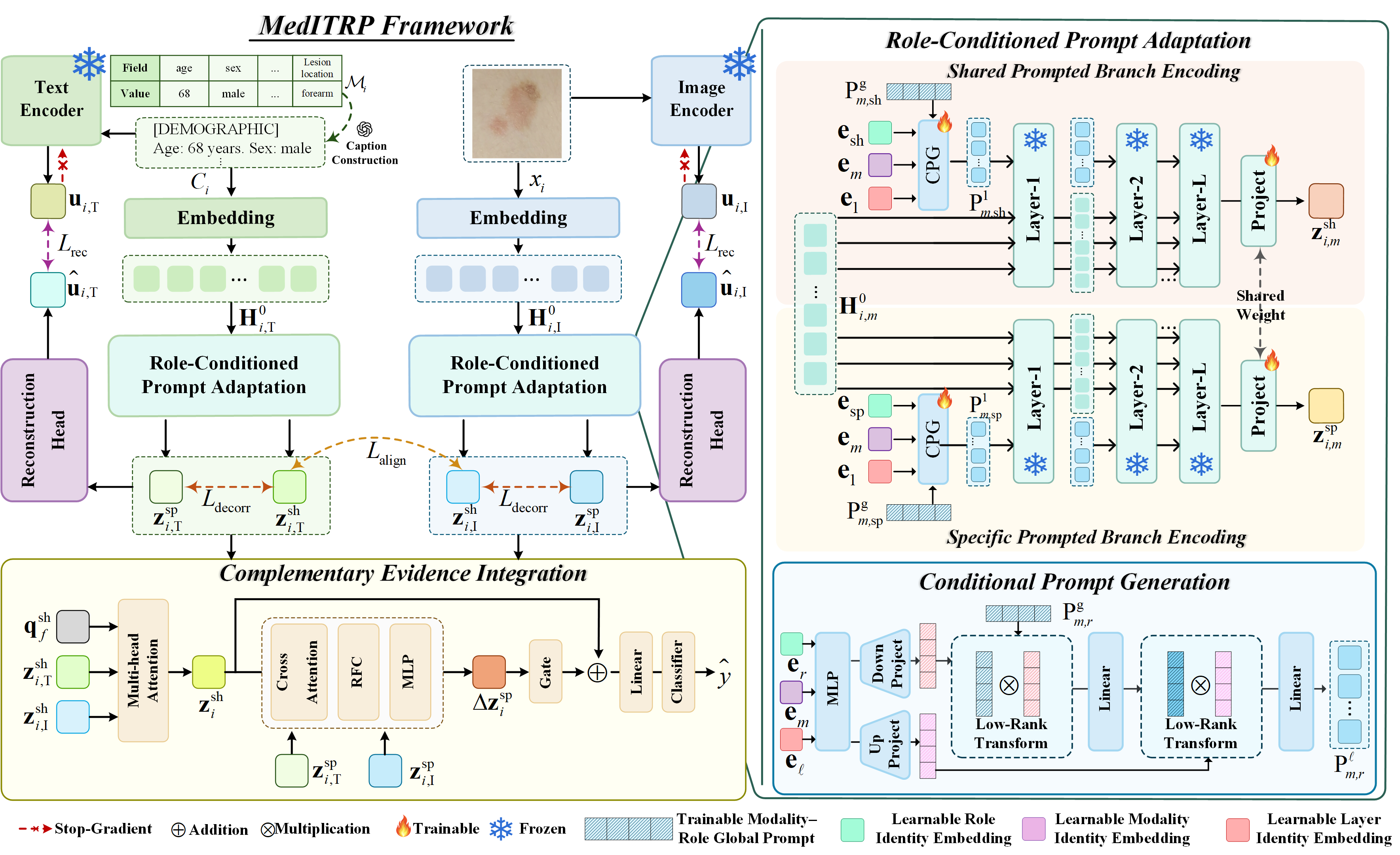}
\caption{The framework of the proposed MedITRP, which comprises grouped structured caption construction, role-conditioned shared-specific prompt adaptation, and complementary
evidence integration. The right panel details the conditional generation and layer-wise insertion of prompts into the shared and modality-specific encoding branches.}
\label{overview}
\end{figure*}

\section{Related Work}

\subsection{Medical Image-Tabular Representation Learning}

Combining imaging findings with clinical metadata leverages their complementary diagnostic value for disease prediction. Early architectures establish cross-modal feature interactions~\cite{polsterl2021daft,duenias2025hyperfusion,bao2026uicsurv}, exemplified by DAFT~\cite{polsterl2021daft}, which modulates image feature maps using tabular attributes. Self-supervised pretraining shifts the emphasis toward representation alignment: MMCL~\cite{hager2023mmcl} learns cross-modal correspondence through contrastive objectives, and TIP~\cite{du2024tip} couples masked tabular reconstruction with cross-modal matching and contrastive learning to accommodate incomplete tables. Foundation models have enabled alternative adaptation paradigms: MMPFN~\cite{kim2026multimodalpfn} projects visual embeddings into a pretrained tabular foundation model, whereas LIFT~\cite{dinh2022lift}, TabLLM~\cite{hegselmann2023tabllm}, and Vo et al.~\cite{vo2025fvlm} serialize tabular records into natural-language sequences for pretrained language or vision-language encoders. CITab~\cite{fu2026citab} moves past record-level serialization by exploiting column-header semantics and prototype-guided specialization across heterogeneous clinical schemas. By treating tabular attributes as flat sequences or isolated fields, these textualization and column-level methods overlook higher-level semantic groupings among clinically related variables.

\subsection{Prompt Adaptation for Vision-Language Models}

Prompt learning adapts frozen VLMs to downstream tasks through learnable context tokens. CoOp~\cite{zhou2022coop} and CoCoOp~\cite{zhou2022cocoop} optimize static and image-conditioned textual prompts, respectively, while MaPLe~\cite{khattak2023maple} coordinates prompt adaptation across both visual and textual encoder branches. Within medical imaging, MCPL~\cite{wang2024mcpl} captures graph-guided dependencies among anatomy-pathology, visual, and textual prompts, and CILMP~\cite{du2025cilmp} applies image-conditioned low-rank interventions to LLM-derived disease representations to construct instance-adaptive prompts. Optimizing prompts toward a single task objective, however, conflates cross-modal commonality with modality-specific diagnostic cues, limiting adaptation under partial image-tabular overlap.

\subsection{Shared-Specific Representation Learning}

Shared-specific representation learning factorizes multimodal features into cross-modal commonalities and modality-dependent components. MISA~\cite{hazarika2020misa} projects each modality into invariant and specific subspaces regularized by similarity, difference, and reconstruction losses. In clinical multimodal settings, DrFuse~\cite{yao2024drfuse} learns shared and
modality-distinct representations to accommodate
missing modalities and employs disease-aware
attention to account for patient- and disease-specific
variations in modality significance.STiL~\cite{du2025stil} combines cross-modal contrastive consistency with mutual information minimization for semi-supervised image-tabular classification. Because these methods apply feature decomposition only after backbone extraction, role-aware feature specialization during frozen encoder adaptation remains unaddressed.
\section{Method}

\subsection{Overview}

Given a training set \(\mathcal{D}=\{(x_i,\mathcal{M}_i,y_i)\}_{i=1}^{N}\) of $N$ samples, where each sample consists of a medical image $x_i$, structured clinical metadata $\mathcal{M}_i$, and a class label $y_i$, we propose MedITRP to adapt a frozen biomedical vision-language model for medical image-tabular classification. As illustrated in Fig.~\ref{overview}, MedITRP first converts \(\mathcal{M}_i\) into a grouped structured caption \(C_i\) that preserves both field-value associations and the semantic grouping of clinically related attributes.The image and caption are then processed through shared
and modality-specific prompted pathways.
A low-rank generator derives layer-specific prompts from
trainable global prompts, conditioned on the modality,
representation role, and encoder layer.
This design avoids maintaining independent prompt parameters
at each depth.
The resulting branch representations are denoted by
$\mathbf{z}_{i,m}^{r}$, where
$m\in\{\mathrm{I},\mathrm{T}\}$ indexes the image and text
modalities and $r\in\{\mathrm{sh},\mathrm{sp}\}$ indexes
the shared and modality-specific roles.
Alignment and decorrelation objectives encourage cross-modal
agreement between shared representations and role
differentiation within each modality, respectively.
A reconstruction objective further promotes information
retention from the unprompted encoders. Finally, complementary evidence integration aggregates the shared representations into a cross-modal reference and uses it to retrieve and selectively fuse relevant modality-specific evidence for final prediction.
\subsection{Grouped Structured Caption Construction}

Clinical metadata consist of heterogeneous fields with distinct semantics and data types. We represent them at two complementary levels. At the field level, field-specific verbalization retains explicit associations between clinical variables and their values, while at the group level, learnable group tokens mark semantic group boundaries, providing additional structural cues for contextual encoding.

Let
\(\mathcal{M}_i=\{(n_j,v_{i,j})\}_{j=1}^{J}\), where $J$ is the number of clinical fields, and \(n_j\) and
\(v_{i,j}\) denote the name and sample-specific value of the \(j\)-th
field, respectively. Since an isolated value lacks explicit field context for the pretrained text encoder, we convert each
field-value pair into a concise natural-language description using a
predefined template, expressed as
\(f_{i,j}=\operatorname{Template}(n_j,v_{i,j})\). This verbalization
explicitly associates each value with its corresponding field name,
allowing the text encoder to interpret heterogeneous metadata entries
within their clinical contexts. 

However, simply concatenating these descriptions into a flat sequence does not preserve the higher-level organization among clinically related fields. To preserve this structure,  we use a large language model to
construct a fixed grouping schema for each dataset based only on the
training-set metadata. This dataset-level procedure is performed once
before model training, and the resulting schema is shared across all
samples. The schema defines an ordered partition
\(\mathcal{G}=\{G_k\}_{k=1}^{K}\) of the field index set
\(\{1,\ldots,J\}\), where $K$ denotes the number of semantic
groups. The order of fields within each group is also fixed. Each group \(G_k\) is assigned a dedicated special token
\(\langle G_k\rangle\), which is added to the tokenizer vocabulary and
whose embedding is learned during training. For each sample, the
field-value descriptions are arranged according to the fixed schema,
with the corresponding group token inserted immediately before the
fields in each group. The grouped structured caption is constructed as
\begin{equation}
C_i=
\big[
\langle G_1\rangle;
(f_{i,j})_{j\in G_1};
\ldots;
\langle G_K\rangle;
(f_{i,j})_{j\in G_K}
\big],
\label{eq:grouped_caption}
\end{equation}
where the semicolons indicate sequence concatenation. In this representation, the field descriptions retain field-value associations, while the group tokens explicitly mark the higher-level organization among related fields. 
The resulting caption \(C_i\) is then fed into the pretrained text encoder, paired with the corresponding image \(x_i\).

\subsection{Role-Conditioned Prompt Adaptation}

Rather than decomposing representations after feature extraction~\cite{hazarika2020misa,yao2024drfuse},
MedITRP incorporates shared-specific representation learning into
the layer-wise adaptation of frozen encoders.
For each modality, we establish two parallel encoding pathways to
capture cross-modal commonality and modality-specific information,
respectively.
These pathways are differentiated through role-conditioned prompts
generated according to the modality, representation role, and
encoder layer.
Complementary representation objectives further regulate the
properties of the resulting features.

\paragraph{Conditional Prompt Generation}
Deep prompts, as adopted in VPT~\cite{jia2022vpt}, enable
layer-specific adaptation through independently parameterized
prompts. In contrast, reusing an identical prompt across
layers does not explicitly account for encoder depth.
To combine layer-specific adaptation with parameter sharing
across layers, we introduce a conditional prompt generation
mechanism. Specifically, for each modality $m$ and
representation role $r$, we maintain a trainable global
prompt $\mathbf{P}_{m,r}^{\mathrm{g}}\in
\mathbb{R}^{N_{\mathrm{p}}\times d_m}$, which serves as
the common basis for generating layer-specific prompts
across all $L$ Transformer layers. Here, $N_{\mathrm{p}}$ denotes the prompt length, and $d_m$ is the hidden dimension of the corresponding encoder. To adapt the global prompt to a specific layer $\ell \in \{1,\ldots,L\}$, we introduce three learnable contextual embeddings: modality embedding $\mathbf{e}_m$, role embedding $\mathbf{e}_r$, and layer embedding $\mathbf{e}_\ell$. Together, these embeddings condition a bottleneck transformation that maps the global prompt to its layer-specific form, i.e.,
\begin{equation}
\begin{gathered}
\mathbf{c}_{m,r}^{\ell}
=
\operatorname{MLP}_{\mathrm{p},m}\!\left(
[\mathbf{e}_m;\mathbf{e}_r;\mathbf{e}_\ell]
\right), \\
\mathbf{P}_{m,r}^{\ell}
=
\operatorname{LN}\!\left(
\operatorname{ReLU}\!\left(
\mathbf{P}_{m,r}^{\mathrm{g}}
\mathbf{D}_{m}\!\left(\mathbf{c}_{m,r}^{\ell}\right)
\right)
\mathbf{U}_{m}\!\left(\mathbf{c}_{m,r}^{\ell}\right)
\right),
\end{gathered}
\label{eq:role_prompt}
\end{equation}
where $[\cdot;\cdot]$ denotes feature concatenation and $\mathbf{c}_{m,r}^{\ell}$ is the joint conditioning representation associated with modality $m$, representation role $r$, and encoder layer $\ell$. Rather than directly generating a full-dimensional transformation matrix, we parameterize the transformation through a pair of context-dependent projection matrices with a bottleneck dimension $d_b \ll d_m$. Specifically, two low-rank weight-generation heads of factorization rank $d_{\mathrm{lr}}$ map $\mathbf{c}_{m,r}^{\ell}$ to the down-projection matrix $\mathbf{D}_{m}(\mathbf{c}_{m,r}^{\ell})\in\mathbb{R}^{d_m\times d_b}$ and the up-projection matrix $\mathbf{U}_{m}(\mathbf{c}_{m,r}^{\ell})\in\mathbb{R}^{d_b\times d_m}$, respectively. This conditional bottleneck transformation establishes
a shared parameterization across encoder depths while
allowing nonlinear, context-dependent modulation
of the global prompts. The conditioning multilayer perceptron and the low-rank weight-generation heads are parameterized separately for the image and text encoders, with their parameters shared across representation roles and encoder layers within each modality. The generated prompt $\mathbf{P}_{m,r}^{\ell}$ retains the shape of the corresponding global prompt while adapting its content to the specified encoding context.
\paragraph{Prompted Branch Encoding} Within each modality, the shared and modality-specific
pathways use the same frozen Transformer parameters
but follow distinct encoding trajectories through the
layer-wise insertion of role-conditioned prompts.
Let $\mathbf{H}_{i,m}^{0}$ denote the initial token
sequence of sample $i$ obtained from the embedding layer
of encoder $m$, prior to the first Transformer block.
Both pathways start from the same sequence, such that
$\mathbf{H}_{i,m,r}^{0}=\mathbf{H}_{i,m}^{0}$. At each layer \(\ell\in\{1,\ldots,L\}\), the corresponding
prompt \(\mathbf{P}_{m,r}^{\ell}\) is prepended to the
current token sequence before being processed by the
frozen Transformer block. The layer-wise encoding
process is formulated as
\begin{equation}
\mathbf{H}_{i,m,r}^{\ell}
=
\operatorname{Strip}_{N_{\mathrm{p}}}\!\left(
F_m^{\ell}\!\left(
\big[
\mathbf{P}_{m,r}^{\ell};
\mathbf{H}_{i,m,r}^{\ell-1}
\big]
\right)
\right),
\label{eq:prompt_insertion}
\end{equation}
where \(F_m^{\ell}\) denotes the \(\ell\)-th frozen Transformer block of encoder \(m\), and \(\operatorname{Strip}_{N_{\mathrm{p}}}\) removes the first \(N_{\mathrm{p}}\) tokens from its output. Although the prompt tokens are discarded after each
block, their influence is propagated through the
updated input-token representations. Each subsequent
block receives its own conditionally generated prompt. After all \(L\) blocks, \(\mathbf{H}_{i,m,r}^{L}\) contains the encoded input tokens without the inserted prompt tokens. We use its first token as the global summary of the corresponding pathway and obtain the branch representation as \(\mathbf{z}_{i,m}^{r}=\operatorname{Proj}_{m}(\mathbf{H}_{i,m,r}^{L}[0])\), where \(\operatorname{Proj}_{m}\) denotes the projection head for modality \(m\). The resulting branch representations lie in a common feature space of dimension \(d_f\). Within each modality, the shared and modality-specific
pathways use the same projection head, ensuring that
both representation roles are mapped into a common
feature space through an identical transformation.

\paragraph{Representation Objectives}
The obtained shared and modality-specific branch representations are jointly shaped by three complementary objectives that promote cross-modal agreement, reduce redundancy between representation roles, and encourage the retention of information from the pretrained encoders. We first promote cross-modal agreement by aligning the shared image and text representations. 
For a mini-batch of size \(B\), the directional InfoNCE loss and
symmetric cross-modal alignment objective are defined as
\begin{equation}
\begin{gathered}
\mathcal{L}_{\mathrm{InfoNCE}}^{\mathrm{I}\rightarrow \mathrm{T}}
=
-\frac{1}{B}\sum_{i=1}^{B}
\log
\frac{
\exp\!\left(
\cos\!\left(
\mathbf{z}^{\mathrm{sh}}_{i,\mathrm{I}},
\mathbf{z}^{\mathrm{sh}}_{i,\mathrm{T}}
\right)/\tau
\right)
}{
\sum_{j=1}^{B}
\exp\!\left(
\cos\!\left(
\mathbf{z}^{\mathrm{sh}}_{i,\mathrm{I}},
\mathbf{z}^{\mathrm{sh}}_{j,\mathrm{T}}
\right)/\tau
\right)
},\\
\mathcal{L}_{\mathrm{align}}
=
\frac{1}{2}
\left(
\mathcal{L}_{\mathrm{InfoNCE}}^{\mathrm{I}\rightarrow \mathrm{T}}
+
\mathcal{L}_{\mathrm{InfoNCE}}^{\mathrm{T}\rightarrow \mathrm{I}}
\right),
\end{gathered}
\label{eq:alignment}
\end{equation}
where $\tau$ is the temperature parameter and $\cos(\cdot,\cdot)$ denotes cosine similarity. Shared
representations from the same sample constitute  positive pairs, whereas those from different samples within the mini-batch serve as negative pairs. Although alignment encourages cross-modal consistency,
it does not directly regulate the relationship between
shared and modality-specific representations within
each modality. To reduce linear redundancy between
the two representation roles, we introduce a
within-modality decorrelation objective, i.e.,
\begin{equation}
\mathcal{L}_{\mathrm{decorr}}
=
\frac{1}{2d_f^2}
\sum_{m\in\{\mathrm{I},\mathrm{T}\}}
\left\|
\frac{
(\mathbf{Z}_{m}^{\mathrm{sh}})^{\top}
\mathbf{Z}_{m}^{\mathrm{sp}}
}{B}
\right\|_{F}^{2},
\label{eq:decorrelation}
\end{equation}

where \(\|\cdot\|_{F}\) denotes the Frobenius norm,
\(\mathbf{Z}_{m}^{r}\) denotes the
feature-wise standardized batch representation matrix for role
\(r\), and \(d_f\) is the representation dimensionality. By penalizing cross-correlations across all pairs of
shared and modality-specific feature dimensions, this
objective encourages representation differentiation
within each modality. However, minimizing linear
redundancy alone does not ensure that the joint
representations retain information from the
pretrained encoder. To encourage information retention while differentiating
the two representation roles, we introduce a joint feature
reconstruction objective using the detached global
representation \(\mathbf{u}_{i,m}\) from the corresponding
unprompted encoder as the reconstruction target. The shared and modality-specific representations are
first mapped into a common reconstruction space through
role-specific affine projections. The projected features
are then summed and passed through a modality-specific
decoder. The joint reconstruction process and its
objective are formulated as
\begin{equation}
\begin{gathered}
\hat{\mathbf{u}}_{i,m}
=
\mathcal{R}_m\left(
\mathcal{A}_{m,\mathrm{sh}}(\mathbf{z}_{i,m}^{\mathrm{sh}})
+
\mathcal{A}_{m,\mathrm{sp}}(\mathbf{z}_{i,m}^{\mathrm{sp}})
\right),\\
\mathcal{L}_{\mathrm{rec}}
=
\frac{1}{B}\sum_{i=1}^{B}
\sum_{m\in\{\mathrm{I},\mathrm{T}\}}
\left[
1-\cos(\hat{\mathbf{u}}_{i,m},\mathbf{u}_{i,m})
\right],
\end{gathered}
\label{eq:joint_reconstruction}
\end{equation}
where \(\mathcal{A}_{m,r}\) denotes a role-specific
affine projection and \(\mathcal{R}_m\) denotes a
modality-specific reconstruction decoder.This objective encourages the two representation roles
to jointly retain information from the unprompted encoder
by reconstructing its feature direction, complementing
the linear redundancy reduction imposed by the
decorrelation objective.

\subsection{Complementary Evidence Integration}

The informativeness of modality-specific representations
varies across samples, and their direct integration may
introduce redundant or task-irrelevant information~\cite{chen2022pathomic,yu2026amfmedit}.
We therefore propose the Complementary Evidence Integration module to retrieve and selectively fuse complementary modality-specific evidence conditioned on the cross-modal shared representation. Specifically, for each representation role, the image
and text representations are stacked as two feature
tokens, forming
\(\mathbf{E}_i^r\in\mathbb{R}^{2\times d_f}\).
A learnable query \(\mathbf{q}_f^{\mathrm{sh}}\)
attends to \(\mathbf{E}_i^{\mathrm{sh}}\) as keys
and values to obtain the aggregated shared
representation \(\mathbf{z}_i^{\mathrm{sh}}\).
The resulting shared representation then serves as
a sample-specific query in cross-attention over
\(\mathbf{E}_i^{\mathrm{sp}}\) to retrieve the
modality-specific representation
\(\mathbf{z}_i^{\mathrm{sp}}\).
The contribution of the retrieved evidence is subsequently determined from
its relation to the shared representation.

To model this relation, we define a relational feature construction operator of two vectors $\mathbf{x}$ and $\mathbf{y}$ as \(\operatorname{RFC}(\mathbf{x},\mathbf{y})=[\mathbf{x};\mathbf{x}-\mathbf{y};\mathbf{x}\odot\mathbf{y}]\), where \([\cdot;\cdot]\) denotes feature concatenation and \(\odot\) denotes element-wise multiplication. When applied to the retrieved modality-specific and
shared representations, RFC combines the retrieved
feature with its element-wise difference from and
multiplicative interaction with the shared reference. The resulting relational feature is transformed into
a guided modality-specific residual, whose contribution
to the fused representation is regulated through
feature-wise gating, i.e.,
\begin{equation}
\begin{gathered}
\Delta\mathbf{z}_i^{\mathrm{sp}}
=
\operatorname{LN}\!\left(
\operatorname{MLP}(\operatorname{RFC}(\mathbf{z}_i^{\mathrm{sp}},\mathbf{z}_i^{\mathrm{sh}}))
\right),\\
\mathbf{g}_i
=
\left[
\mathbf{z}_i^{\mathrm{sh}};
\Delta\mathbf{z}_i^{\mathrm{sp}};
\mathbf{z}_i^{\mathrm{sh}}
\odot
\Delta\mathbf{z}_i^{\mathrm{sp}}
\right],\\
\mathbf{z}_i^{\mathrm{fuse}}
=
\operatorname{LN}\!\left(
\mathbf{z}_i^{\mathrm{sh}}
+
\operatorname{Gate}(\mathbf{g}_i)
\odot
\Delta\mathbf{z}_i^{\mathrm{sp}}
\right),
\end{gathered}
\label{eq:gated_fusion}
\end{equation}
where \(\operatorname{Gate}(\cdot)\) is implemented
as an MLP with a sigmoid output, producing
\(d_f\)-dimensional gating weights.
The aggregated shared representation serves as the
residual reference, while the feature-wise gate
modulates the contribution of the guided
modality-specific residual to the fused representation.

The fused representation receives the primary
classification supervision, while auxiliary
classification supervision is imposed on the
aggregated shared representation and the guided
modality-specific residual to encourage their
intermediate task discriminability. The classification objective and the complete training objective are defined as
\begin{equation}
\begin{gathered}
\mathcal{L}_{\mathrm{cls}}
=
\mathcal{L}_{\mathrm{fuse}}
+
\lambda_{\mathrm{aux}}
\mathcal{L}_{\mathrm{aux}}
,\\
\mathcal{L}
=
\mathcal{L}_{\mathrm{cls}}
+
\lambda_{\mathrm{align}}\mathcal{L}_{\mathrm{align}}
+
\lambda_{\mathrm{decorr}}\mathcal{L}_{\mathrm{decorr}}
+
\lambda_{\mathrm{rec}}\mathcal{L}_{\mathrm{rec}},
\end{gathered}
\label{eq:overall_objective}
\end{equation}
where \(\mathcal{L}_{\mathrm{fuse}}\) is the cross-entropy loss
computed from the fused representation
\(\mathbf{z}_i^{\mathrm{fuse}}\), and
\(\mathcal{L}_{\mathrm{aux}}
=
\mathcal{L}_{\mathrm{sh}}
+
\mathcal{L}_{\mathrm{sp}}\)
denotes the auxiliary classification loss. Here,
\(\mathcal{L}_{\mathrm{sh}}\) and
\(\mathcal{L}_{\mathrm{sp}}\) are the cross-entropy losses computed
from the aggregated shared representation
\(\mathbf{z}_i^{\mathrm{sh}}\) and the guided modality-specific
residual \(\Delta\mathbf{z}_i^{\mathrm{sp}}\), respectively. The hyperparameters $\lambda_{\text{aux}}$, $\lambda_{\text{align}}$, $\lambda_{\text{decorr}}$, and $\lambda_{\text{rec}}$ balance the corresponding representation objectives.

\section{Experiments}

\subsection{Datasets}

We evaluate MedITRP on four medical image-tabular
classification tasks derived from three publicly available
datasets. The Chinese Mammography Database (CMMD)~\cite{cai2023cmmd} contains mammographic
images of breast abnormalities with pathology-confirmed
diagnoses and corresponding clinical metadata.
PAD-UFES-20 (PU20)~\cite{pacheco2020padufes20} comprises smartphone-acquired skin-lesion images and demographic information, medical history, and lesion characteristics across six diagnostic categories.
The Curated Breast Imaging Subset of the Digital Database for Screening Mammography (CBIS-DDSM)~\cite{lee2017cbisddsm} provides mammographic
images with pathology labels and morphological descriptors.
We use its mass (Mass) and calcification (Calc) subsets
for benign-malignant classification. We adopt the predefined training and test partitions for Mass and Calc, while CMMD and PU20 are randomly split at the patient level with an 8:2 ratio. For each task, 10\% of the original training partition is held out for validation at the patient level. Table~\ref{tab:dataset_statistics} summarizes the dataset statistics.

\begin{table}[t]
\caption{
Statistics of the datasets used in our experiments.
Num. and Cat. denote the numbers of numerical and
categorical clinical fields, respectively.
}
\label{tab:dataset_statistics}
\centering
\small
\begin{tabular*}{\columnwidth}{
    @{\extracolsep{\fill}}lcccccc@{}
}
\toprule
Dataset
& Train
& Val.
& Test
& Num.
& Cat.
& Classes \\
\midrule
CMMD & 3746 & 416 & 1040 & 1 & 3  & 2 \\
PU20 & 1654 & 184 & 460  & 3 & 18 & 6 \\
Mass & 1186 & 132 & 378  & 3 & 5  & 2 \\
Calc & 1390 & 155 & 326  & 3 & 5  & 2 \\
\bottomrule
\end{tabular*}
\end{table}

\subsection{Implementation Details}

For all datasets, we use the provided images without additional lesion detection or region cropping, resize them to $224\times224$, and apply the pretrained BiomedCLIP normalization. Sample identifiers, image paths, and
target labels are excluded from clinical metadata. We use GPT-5.2 to construct a fixed grouping
schema for each dataset in a zero-shot manner,
using only field names and their semantic descriptions.
Numerical, categorical, and Boolean fields are
verbalized using predefined field-specific templates,
with missing or invalid values represented as
``unknown.'' The captions are tokenized
using the BiomedCLIP tokenizer and padded or truncated
to 256 tokens.

We adopt BiomedCLIP~\cite{zhang2025biomedclip} with
a base Vision Transformer with $16\times16$ image patches~\cite{dosovitskiy2021vit} and
PubMedBERT~\cite{gu2021pubmedbert} as the frozen image
and text encoders, respectively. The prompt length
is set to $N_{\mathrm{p}}=4$, and role-conditioned
prompts are inserted into all 12 Transformer layers
of both encoders. The role representations are projected from 768 dimensions to a common fusion dimension of $d_f=384$. For conditional prompt generation, the modality, role, and layer embeddings $\mathbf{e}_m$, $\mathbf{e}_r$, and $\mathbf{e}_\ell$ are each set to 384 dimensions, and their concatenation is mapped from 1,152 to 384 dimensions before passing to weight-generation heads with a factorization rank of $d_{\mathrm{lr}}=16$. We empirically set the balancing weights to $\lambda_{\mathrm{align}} = \lambda_{\mathrm{decorr}} = 0.1$ and $\lambda_{\mathrm{rec}} = \lambda_{\mathrm{aux}} = 0.05$ across all experiments. Training uses AdamW~\cite{loshchilov2019adamw} for 50 epochs, batch size 64, and learning rate $10^{-4}$ on one NVIDIA A800 GPU.

Following MMPFN~\cite{kim2026multimodalpfn}, we report classification accuracy on PU20, Mass, and Calc, and following MulTaBench~\cite{arazi2026multabench}, the area under the receiver operating characteristic curve (AUC) on CMMD.
Model checkpoints and hyperparameters are selected
by performance on the validation set. Results are
reported as mean $\pm$ standard deviation over three
independent runs.

\begin{table*}[t]
\caption{Comparison with representative unimodal and 
multimodal methods. Checkmarks indicate the input 
modalities used for downstream prediction. Results 
are reported as mean $\pm$ standard deviation (\%). 
\textbf{Bold} and \underline{underlined} values denote 
the best and second-best mean results, respectively.}
\label{tab:comparison}
\centering
\small
\setlength{\tabcolsep}{2pt}
\renewcommand{\arraystretch}{1.21}

\begin{tabular*}{\textwidth}{
    @{\extracolsep{\fill}}ccccccc@{}
}
\toprule

\multirow{2}{*}{\textbf{Method}}
& \multicolumn{2}{c}{\textbf{Modality}}
& \textbf{CMMD}
& \textbf{PU20}
& \textbf{Mass}
& \textbf{Calc} \\

& Image
& Tabular
& AUC
& Accuracy
& Accuracy
& Accuracy \\

\midrule

Swin Transformer~\cite{liu2021swin}
& $\checkmark$ &
& $64.17 \pm 0.32$
& $68.55 \pm 0.27$
& $72.22 \pm 0.37$
& $72.39 \pm 0.25$ \\

ConvNeXt~\cite{liu2022convnext}
& $\checkmark$ &
& $64.33 \pm 0.30$
& $65.07 \pm 0.10$
& $70.46 \pm 0.76$
& $70.76 \pm 0.81$ \\

BMCLIP-I~\cite{zhang2025biomedclip}
& $\checkmark$ &
& $61.49 \pm 0.02$
& $68.55 \pm 0.21$
& $69.67 \pm 0.33$
& $67.08 \pm 0.15$ \\

BMCLIP-T~\cite{zhang2025biomedclip}
& & $\checkmark$
& $68.45 \pm 0.03$
& $54.71 \pm 0.20$
& $77.42 \pm 0.12$
& $63.50 \pm 0.25$ \\

TabPFN~\cite{hollmann2025tabpfn}
& & $\checkmark$
& $77.77 \pm 0.04$
& $78.12 \pm 0.74$
& $79.28 \pm 0.12$
& $69.94 \pm 0.25$ \\

\midrule

DAFT~\cite{polsterl2021daft}
& $\checkmark$ & $\checkmark$
& $73.42 \pm 0.22$
& $77.61 \pm 1.24$
& $79.81 \pm 0.82$
& $73.93 \pm 0.25$ \\

MaPLe~\cite{khattak2023maple}
& $\checkmark$ & $\checkmark$
& $65.76 \pm 0.71$
& $70.94 \pm 0.57$
& $71.87 \pm 2.19$
& $68.30 \pm 1.01$ \\

MMCL~\cite{hager2023mmcl}
& $\checkmark$ & $\checkmark$
& $72.76 \pm 0.27$
& $74.28 \pm 0.54$
& $77.60 \pm 0.25$
& $69.84 \pm 0.63$ \\

AutoMM~\cite{tang2024automl}
& $\checkmark$ & $\checkmark$
& $74.22 \pm 0.34$
& $81.96 \pm 0.38$
& $80.60 \pm 1.25$
& $77.40 \pm 0.77$ \\

DrFuse~\cite{yao2024drfuse}
& $\checkmark$ & $\checkmark$
& $74.83 \pm 0.11$
& $83.84 \pm 0.20$
& \underline{$81.04 \pm 0.15$}
& \underline{$78.53 \pm 0.67$} \\

HEALNet~\cite{hemker2024healnet}
& $\checkmark$ & $\checkmark$
& $75.14 \pm 0.20$
& $82.46 \pm 0.13$
& $77.69 \pm 0.40$
& $75.46 \pm 0.61$ \\

TIP~\cite{du2024tip}
& $\checkmark$ & $\checkmark$
& $69.87 \pm 0.57$
& $76.52 \pm 0.31$
& $80.86 \pm 0.12$
& $77.61 \pm 1.09$ \\

BMCLIP-ITC~\cite{zhang2025biomedclip}
& $\checkmark$ & $\checkmark$
& $69.00 \pm 0.04$
& $77.61 \pm 0.53$
& $76.54 \pm 0.25$
& $68.61 \pm 0.15$ \\

FVLM-AI-Breast~\cite{vo2025fvlm}
& $\checkmark$ & $\checkmark$
& $68.90 \pm 0.22$
& $78.19 \pm 0.45$
& $78.40 \pm 0.40$
& $72.39 \pm 0.31$ \\

MMPFN~\cite{kim2026multimodalpfn}
& $\checkmark$ & $\checkmark$
& \underline{$77.94 \pm 0.34$}
& \underline{$85.58 \pm 0.80$}
& $75.31 \pm 1.96$
& $75.36 \pm 1.51$ \\

\midrule

\textbf{MedITRP}
& $\checkmark$ & $\checkmark$
& {\boldmath $81.98 \pm 0.34$}
& {\boldmath $85.87 \pm 0.62$}
& {\boldmath $82.10 \pm 0.13$}
& {\boldmath $79.55 \pm 0.38$} \\

\bottomrule
\end{tabular*}
\end{table*}

\subsection{Comparison with Existing Methods}

Table~\ref{tab:comparison} compares MedITRP with 15 representative unimodal and multimodal baselines across four medical image-tabular classification tasks. The baselines cover image-only and tabular-only predictors, self-supervised and supervised multimodal learning, frozen VLM adaptation, and shared-specific representation learning. For BiomedCLIP~\cite{zhang2025biomedclip}, we include its single-modality variants, namely BMCLIP-I and BMCLIP-T, as well as BMCLIP-ITC, which directly concatenates its frozen image and text embeddings.

Among unimodal baselines, TabPFN~\cite{hollmann2025tabpfn} outperforms all image-only methods on CMMD, PU20, and Mass, whereas Swin Transformer~\cite{liu2021swin} outperforms TabPFN on Calc. MedITRP surpasses the strongest unimodal baseline by 2.82-7.75 percentage points across the four tasks, highlighting the complementary diagnostic value of both modalities. Among multimodal baselines, MMPFN~\cite{kim2026multimodalpfn} achieves the highest performance on CMMD and PU20 but trails MedITRP by 6.79 and 4.19 percentage points on Mass and Calc, respectively. These results demonstrate the consistent effectiveness of MedITRP across tasks with different unimodal performance profiles.

To further evaluate the proposed adaptation strategy, we compare MedITRP with BMCLIP-ITC, FVLM-AI-Breast~\cite{vo2025fvlm}, and MaPLe~\cite{khattak2023maple}, all implemented using the same frozen BiomedCLIP backbone. Across the four tasks, MedITRP outperforms BMCLIP-ITC by 5.56-12.98 percentage points and FVLM-AI-Breast by 3.70-13.08 percentage points, demonstrating the effectiveness of the proposed structure-aware and role-conditioned adaptation framework over direct feature concatenation and classifier-based adaptation of frozen VLM features. Compared with MaPLe, which couples visual and textual prompts without explicit representation-role separation, MedITRP achieves gains of 10.23-16.22 percentage points. These results support the proposed adaptation strategy that explicitly differentiates shared and modality-specific representations throughout the frozen encoders.

Finally, DrFuse~\cite{yao2024drfuse}, which decomposes shared and modality-specific representations after backbone encoding, achieves the second-best results on Mass and Calc. MedITRP consistently outperforms DrFuse across all four tasks, with larger gains of 7.15 and 2.03 percentage points on CMMD and PU20. This comparison supports integrating shared-specific differentiation into layer-wise encoder adaptation rather than relying solely on post-encoder representation decomposition.

\subsection{Ablation Studies}

\begin{table}[t]
\caption{Ablation study of the core components of MedITRP.
GT, RS, and CPG denote group tokens, role separation,
and conditional prompt generation, respectively.}
\label{tab:core_ablation}
\centering
\footnotesize
\renewcommand{\arraystretch}{1.08}
\setlength{\tabcolsep}{0pt}

\begin{tabular*}{\columnwidth}{@{\extracolsep{\fill}}lcccc@{}}
\toprule
Variant & CMMD & PU20 & Mass & Calc \\
\midrule
w/o GT
& $79.39 \!\pm\! 0.77$
& $\underline{84.86 \!\pm\! 0.41}$
& $\underline{80.95 \!\pm\! 0.22}$
& $\underline{77.61 \!\pm\! 1.00}$ \\
w/o RS
& $\underline{80.24 \!\pm\! 0.23}$
& $84.57 \!\pm\! 0.47$
& $80.60 \!\pm\! 0.87$
& $76.89 \!\pm\! 0.14$ \\
w/o CPG
& $78.30 \!\pm\! 0.54$
& $83.99 \!\pm\! 0.67$
& $80.07 \!\pm\! 0.66$
& $76.07 \!\pm\! 0.66$ \\
\textbf{MedITRP}
& \textbf{81.98\,\(\pm\)\,0.34}
& \textbf{85.87\,\(\pm\)\,0.62}
& \textbf{82.10\,\(\pm\)\,0.13}
& \textbf{79.55\,\(\pm\)\,0.38} \\
\bottomrule
\end{tabular*}
\end{table}

\subsubsection{Ablation of Core Components}

We investigate the effectiveness of two core components
of MedITRP: grouped structured caption construction and
role-conditioned prompt adaptation. The experimental
results are presented in Table~\ref{tab:core_ablation}.

For grouped structured caption construction, removing the
learnable group tokens (w/o GT) retains the field-value
descriptions but eliminates explicit group-level structural
markers. This results in performance decreases of 2.59,
1.01, 1.15, and 1.94 percentage points on CMMD, PU20,
Mass, and Calc, respectively. These consistent decreases
indicate that field-value verbalization alone is less
effective than incorporating explicit semantic group
organization. The results highlight the importance of
representing clinical metadata at both the field and
group levels when adapting pretrained biomedical VLMs.

For role-conditioned prompt adaptation, we examine the
contributions of role separation and conditional prompt
generation. Removing role separation (w/o RS) retains
conditional prompt generation but employs a unified
encoding pathway for each modality. This reduces AUC
on CMMD by 1.74 percentage points and accuracy on PU20,
Mass, and Calc by 1.30, 1.50, and 2.66 percentage
points, respectively. Removing conditional prompt
generation (w/o CPG) retains the role-separated pathways
but replaces the conditional generator with independently
learnable layer-wise prompts. This reduces AUC on CMMD
by 3.68 percentage points and accuracy on PU20, Mass,
and Calc by 1.88, 2.03, and 3.48 percentage points,
respectively. These results support the joint design of
role-separated pathways and conditional prompt generation
for adapting pretrained biomedical VLMs.
\subsubsection{Ablation of Role-Conditioned Prompt Designs}

We further investigate the contribution of each conditioning 
factor in role-conditioned prompt generation. As shown in 
Table~\ref{tab:prompt_ablation}, removing any of the modality, 
role, or layer embeddings consistently reduces mean performance 
across all four tasks. Notably, removing the role embedding 
leads to the largest performance decreases on PU20 and Mass, 
highlighting the importance of explicitly specifying representation 
roles during prompt generation. These results support jointly 
conditioning prompt generation on modality, representation role, 
and encoder depth.

\begin{table}[t]
\caption{Ablation of prompt conditioning factors. The best and second-best mean results are highlighted
in bold and underline, respectively.}
\label{tab:prompt_ablation}
\centering
\footnotesize
\renewcommand{\arraystretch}{1.08}
\setlength{\tabcolsep}{0pt}

\begin{tabular*}{\columnwidth}{@{\extracolsep{\fill}}lcccc@{}}
\toprule
Variant & CMMD & PU20 & Mass & Calc \\
\midrule
w/o modality
& $79.89 \!\pm\!0.89$
& $\underline{84.06 \!\pm\!0.37}$
& $81.48 \!\pm\!0.87$
& $77.40 \!\pm\!1.29$ \\
w/o role
& $\underline{80.56 \!\pm\!0.48}$
& $83.33 \!\pm\!0.54$
& $80.42 \!\pm\!0.43$
& $77.40 \!\pm\!0.52$ \\
w/o layer
& $80.10 \!\pm\!0.01$
& $83.84 \!\pm\!0.51$
& $\underline{81.57 \!\pm\!0.45}$
& $\underline{77.50 \!\pm\!0.95}$ \\
\midrule
\textbf{MedITRP}
& \textbf{81.98\,\(\pm\)\,0.34}
& \textbf{85.87\,\(\pm\)\,0.62}
& \textbf{82.10\,\(\pm\)\,0.13}
& \textbf{79.55\,\(\pm\)\,0.38} \\
\bottomrule
\end{tabular*}
\end{table}

\subsubsection{Ablation of Objective Terms}
Table~\ref{tab:objective_ablation} examines the contributions
of the representation and auxiliary objectives.
Removing any individual objective reduces mean
performance across all four tasks. In particular,
removing $\mathcal{L}_{\mathrm{align}}$ decreases CMMD
AUC by 2.19 percentage points, while removing
$\mathcal{L}_{\mathrm{rec}}$ decreases Calc accuracy
by 2.96 points. Jointly removing the representation
objectives also degrades performance across all tasks, which supports the complementary contributions
of the proposed training objectives.

\begin{table}[t]
\caption{Ablation of the training objectives. Checkmarks indicate enabled objectives, and dashes indicate disabled objectives.}
\label{tab:objective_ablation}
\centering

\footnotesize
\renewcommand{\arraystretch}{1.13}
\setlength{\tabcolsep}{0pt}

\begin{tabular*}{\columnwidth}{@{\extracolsep{\fill}}cccccccc@{}}
\toprule
\multicolumn{4}{c}{Objective Terms}
& \multicolumn{4}{c}{Performance (\%)} \\
\cmidrule(lr){1-4}
\cmidrule(lr){5-8}

$\mathcal{L}_{\mathrm{align}}$
& $\mathcal{L}_{\mathrm{decorr}}$
& $\mathcal{L}_{\mathrm{rec}}$
& $\mathcal{L}_{\mathrm{aux}}$
& CMMD
& PU20
& Mass
& Calc \\
\midrule
-- &
$\checkmark$
& $\checkmark$
& $\checkmark$
& 79.79\(\pm\)0.65
& 85.00\(\pm\)1.08
& 80.60\(\pm\)0.13
& \underline{78.32\(\pm\)0.77} \\

$\checkmark$
& -- & $\checkmark$
& $\checkmark$
& 79.97\(\pm\)2.31
& \underline{85.22\(\pm\)0.36}
& 81.13\(\pm\)0.62
& 77.81\(\pm\)0.14 \\

$\checkmark$
& $\checkmark$
& -- & $\checkmark$
& 80.68\(\pm\)0.37
& 84.71\(\pm\)0.45
& 81.04\(\pm\)0.25
& 76.59\(\pm\)0.63 \\

$\checkmark$
& $\checkmark$
& $\checkmark$
& -- & 80.62\(\pm\)0.43
& 84.28\(\pm\)0.27
& 81.40\(\pm\)0.25
& 77.61\(\pm\)0.66 \\

\midrule

$\checkmark$
& -- & -- & $\checkmark$
& \underline{80.97\(\pm\)1.41}
& 83.70\(\pm\)1.63
& \underline{81.66\(\pm\)0.50}
& 77.61\(\pm\)0.67 \\
-- &
$\checkmark$
& -- & $\checkmark$
& 78.28\(\pm\)2.09
& 82.90\(\pm\)0.63
& 81.22\(\pm\)0.37
& 76.69\(\pm\)0.25 \\
-- & -- &
$\checkmark$
& $\checkmark$
& 78.54\(\pm\)1.04
& 84.57\(\pm\)0.77
& 81.40\(\pm\)0.25
& 77.81\(\pm\)0.29 \\
-- & -- & -- &
$\checkmark$
& 79.51\(\pm\)1.54
& 83.19\(\pm\)0.10
& 80.25\(\pm\)0.70
& 76.89\(\pm\)0.29 \\

\midrule

$\checkmark$
& $\checkmark$
& $\checkmark$
& $\checkmark$
& \textbf{81.98\(\pm\)0.34}
& \textbf{85.87\(\pm\)0.62}
& \textbf{82.10\(\pm\)0.13}
& \textbf{79.55\(\pm\)0.38} \\

\bottomrule
\end{tabular*}
\end{table}

\subsection{Comparison of Structural Token Designs}

\begin{table}[t]
\caption{Effect of different structural token designs.
RGT, CT, and GT denote random group tokens, column
tokens, and semantic group tokens, respectively.
The best and second-best mean results are highlighted
in bold and underline, respectively.}
\label{tab:structural_token_ablation}
\centering
\footnotesize
\renewcommand{\arraystretch}{1.15}
\setlength{\tabcolsep}{2pt}

\begin{tabular*}{\columnwidth}
{@{\extracolsep{\fill}}lcccc@{}}
\toprule
Variant & CMMD & PU20 & Mass & Calc \\
\midrule
None
& $79.39\!\pm\!0.77$
& $\underline{84.86}\!\pm\!0.41$
& $80.95\!\pm\!0.22$
& $77.61\!\pm\!1.00$ \\

RGT
& $\underline{80.19}\!\pm\!0.31$
& $76.67\!\pm\!2.36$
& $80.66\!\pm\!0.08$
& $\underline{78.59}\!\pm\!0.90$ \\

CT
& $78.95\!\pm\!0.27$
& $83.19\!\pm\!0.45$
& $\underline{81.13}\!\pm\!0.13$
& $77.71\!\pm\!0.52$ \\

GT + CT
& $79.84\!\pm\!0.68$
& $84.27\!\pm\!0.72$
& $80.16\!\pm\!0.57$
& $77.30\!\pm\!0.43$ \\
\midrule
\textbf{GT (Ours)}
& $\mathbf{81.98}\!\pm\!0.34$
& $\mathbf{85.87}\!\pm\!0.62$
& $\mathbf{82.10}\!\pm\!0.13$
& $\mathbf{79.55}\!\pm\!0.38$ \\
\bottomrule
\end{tabular*}
\end{table}

Table~\ref{tab:structural_token_ablation} compares the proposed
semantic group tokens (\textit{GT}) with four alternative
configurations. The \textit{None} variant
uses only field-value descriptions and corresponds to \textit{w/o GT}
in Table~\ref{tab:core_ablation}. \textit{RGT} groups the fields
randomly while using the same number of group tokens as \textit{GT}.
\textit{CT} assigns a dedicated token to each clinical field, and
\textit{GT + CT} combines group tokens with field-specific tokens.

\textit{GT} achieves the highest mean performance on 
all four tasks, outperforming \textit{None} by 
1.01-2.59 percentage points and consistently 
surpassing \textit{RGT}. Notably, on PU20, which contains 21 heterogeneous 
clinical variables, random grouping reduces accuracy 
from 84.86\% to 76.67\% and exhibits greater 
run-to-run variability, whereas semantic grouping 
improves accuracy to 85.87\%. This contrast demonstrates that the performance gain stems from clinically meaningful semantic organization rather than merely inserting extra learnable tokens, and that grouping unrelated fields can introduce misleading structural biases. Furthermore, the consistent advantage of \textit{GT} 
over \textit{CT} and \textit{GT + CT} suggests that 
group-level structural markers provide a more 
effective granularity for representing clinical 
metadata.

\subsection{Effect of Layer-Wise Prompt Deployment}

Role separation can be introduced at different stages of
the encoding process. To examine the effect of its placement,
we consider three encoding regimes: unprompted encoding
without prompt insertion, single-path conditional prompting
(SP) with a common representation role, and dual-path
conditional prompting (DP) with separate shared and
modality-specific roles. As shown in Table~\ref{tab:prompt_deployment}, the unprompted baseline across all layers—which relies solely on post-encoder disentanglement—underperforms full-depth MedITRP by 3.61, 1.74, 0.88, and 3.17 percentage points on CMMD, PU20, Mass, and Calc, respectively, demonstrating that in-encoder prompt injection is essential to reshape intermediate feature extraction.

Furthermore, partial and staged schedules exhibit distinct task-dependent trade-offs: deploying DP only in deeper layers from layer 6 onward raises CMMD AUC to 81.39\%, transitioning from early SP to DP at layer 3 improves Calc accuracy to 77.20\%, and a three-stage hybrid schedule across unprompted, SP, and DP stages elevates PU20 accuracy to 85.21\%. However, none of these partial schedules simultaneously optimizes both metadata-rich and imaging-dominant tasks. Deploying DP-CPG across all 12 layers achieves the best performance on every benchmark, validating continuous role-conditioned adaptation throughout the encoding process.

\begin{table}[t]
\caption{Effect of layer-wise prompt deployment.
None denotes unprompted encoding. SP and DP denote single-path and role-separated dual-path
conditional prompting, respectively. $a{:}b$ denotes consecutive
layers from $a$ to $b$.}
\label{tab:prompt_deployment}
\centering
\footnotesize
\renewcommand{\arraystretch}{1.08}
\setlength{\tabcolsep}{0pt}

\begin{tabular*}{\columnwidth}{@{\extracolsep{\fill}}ccc!{\hspace{3pt}}cccc@{}}
\toprule
\multicolumn{3}{@{}c}{Layer Assignment} & \multicolumn{4}{c@{}}{Performance (\%)} \\
\cmidrule(r){1-3} \cmidrule(l){4-7}
None & SP & DP & CMMD & PU20 & Mass & Calc \\
\midrule
1:12 & -- & --
& $78.37\!\pm\!0.21$
& $84.13\!\pm\!0.64$
& \underline{$81.22\!\pm\!0.43$}
& $76.38\!\pm\!0.66$ \\
1:5 & -- & 6:12
& \underline{$81.39\!\pm\!0.40$}
& $84.27\!\pm\!0.51$
& $81.04\!\pm\!0.76$
& $76.89\!\pm\!0.52$ \\
-- & 1:2 & 3:12
& $78.86\!\pm\!1.00$
& $83.70\!\pm\!0.62$
& $80.95\!\pm\!0.38$
& \underline{$77.20\!\pm\!0.15$} \\
-- & 1:5 & 6:12
& $79.37\!\pm\!1.39$
& $84.20\!\pm\!0.67$
& $80.34\!\pm\!0.50$
& $76.48\!\pm\!0.52$ \\
1:2 & 3:5 & 6:12
& $81.08\!\pm\!0.32$
& \underline{$85.21\!\pm\!0.31$}
& $80.33\!\pm\!0.54$
& $76.79\!\pm\!0.76$ \\
\midrule
\textbf{--} & \textbf{--} & \textbf{1:12}
& \textbf{81.98\(\pm\)0.34}
& \textbf{85.87\(\pm\)0.62}
& \textbf{82.10\(\pm\)0.13}
& \textbf{79.55\(\pm\)0.38} \\
\bottomrule
\end{tabular*}
\end{table}

\begin{figure}[t]
\centering
\includegraphics[width=\columnwidth]
{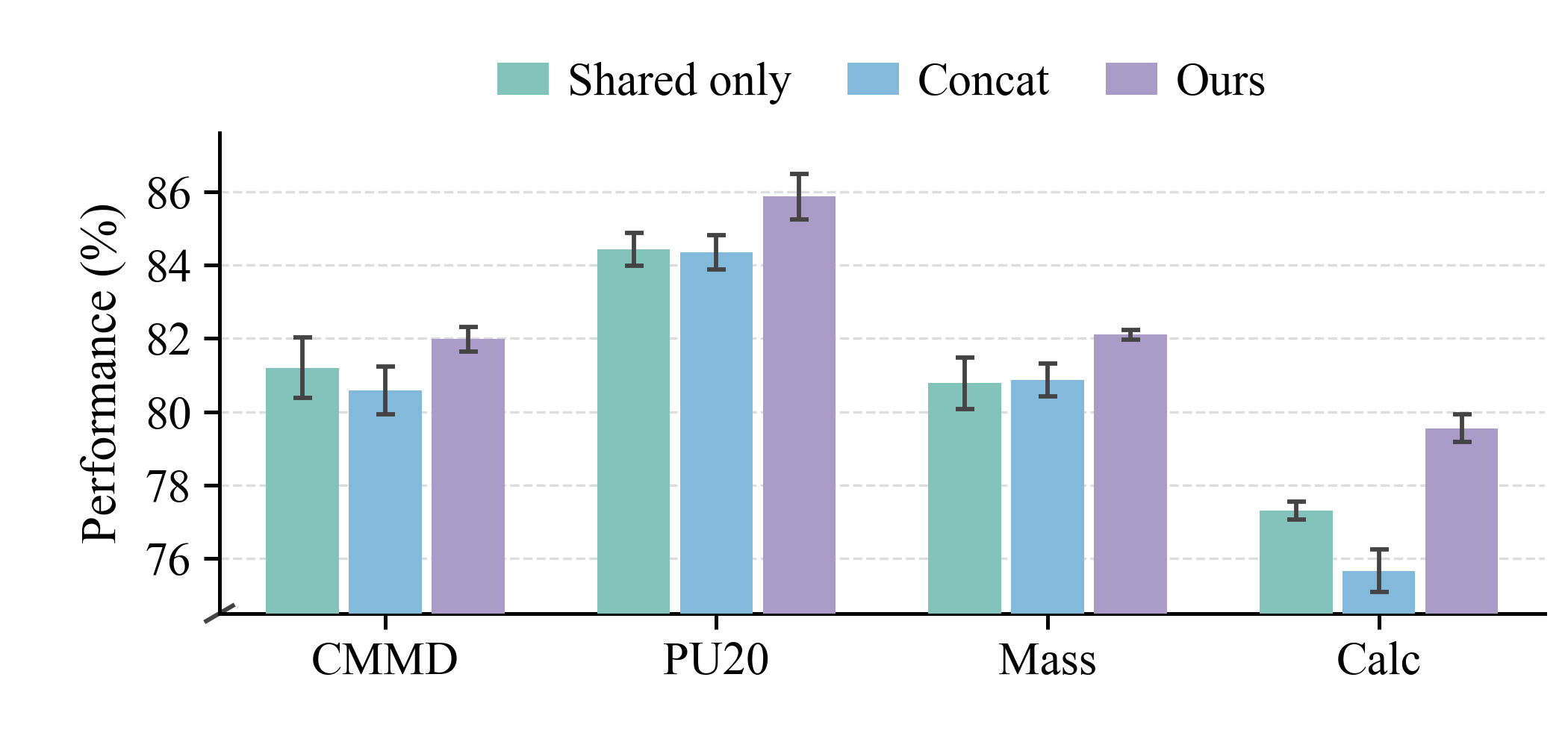}
\caption{Comparison of fusion and prediction strategies on PU20, Mass,
CMMD, and Calc. \textit{Shared only} performs prediction using the aggregated shared
representation and \textit{Concat} directly concatenates \(\mathbf{z}_{i,\mathrm{I}}^{\mathrm{sh}}\), \(\mathbf{z}_{i,\mathrm{T}}^{\mathrm{sh}}\),\(\mathbf{z}_{i,\mathrm{I}}^{\mathrm{sp}}\), and
\(\mathbf{z}_{i,\mathrm{T}}^{\mathrm{sp}}\) before classification. Error bars show one standard deviation.}
\label{fig:fusion_ablation}
\end{figure}

\subsection{Comparison of Fusion and Prediction Strategies}
To assess the contribution of modality-specific evidence
and the benefit of selective fusion, we compare the proposed
strategy with \emph{Shared only} and \emph{Concat},
as shown in Fig.~\ref{fig:fusion_ablation}.Notably, \emph{Concat} underperforms \emph{Shared only} on PU20, CMMD, and Calc, demonstrating that indiscriminately concatenating all modality-specific features introduces sample-irrelevant noise that degrades classification. In contrast, MedITRP consistently surpasses both baselines across all four tasks, validating that using the aggregated shared representation as a sample-specific anchor to retrieve and gate complementary modality-specific evidence effectively suppresses redundancy while preserving diagnostic cues.

\begin{figure}[t]
    \centering
    \includegraphics[width=\columnwidth]{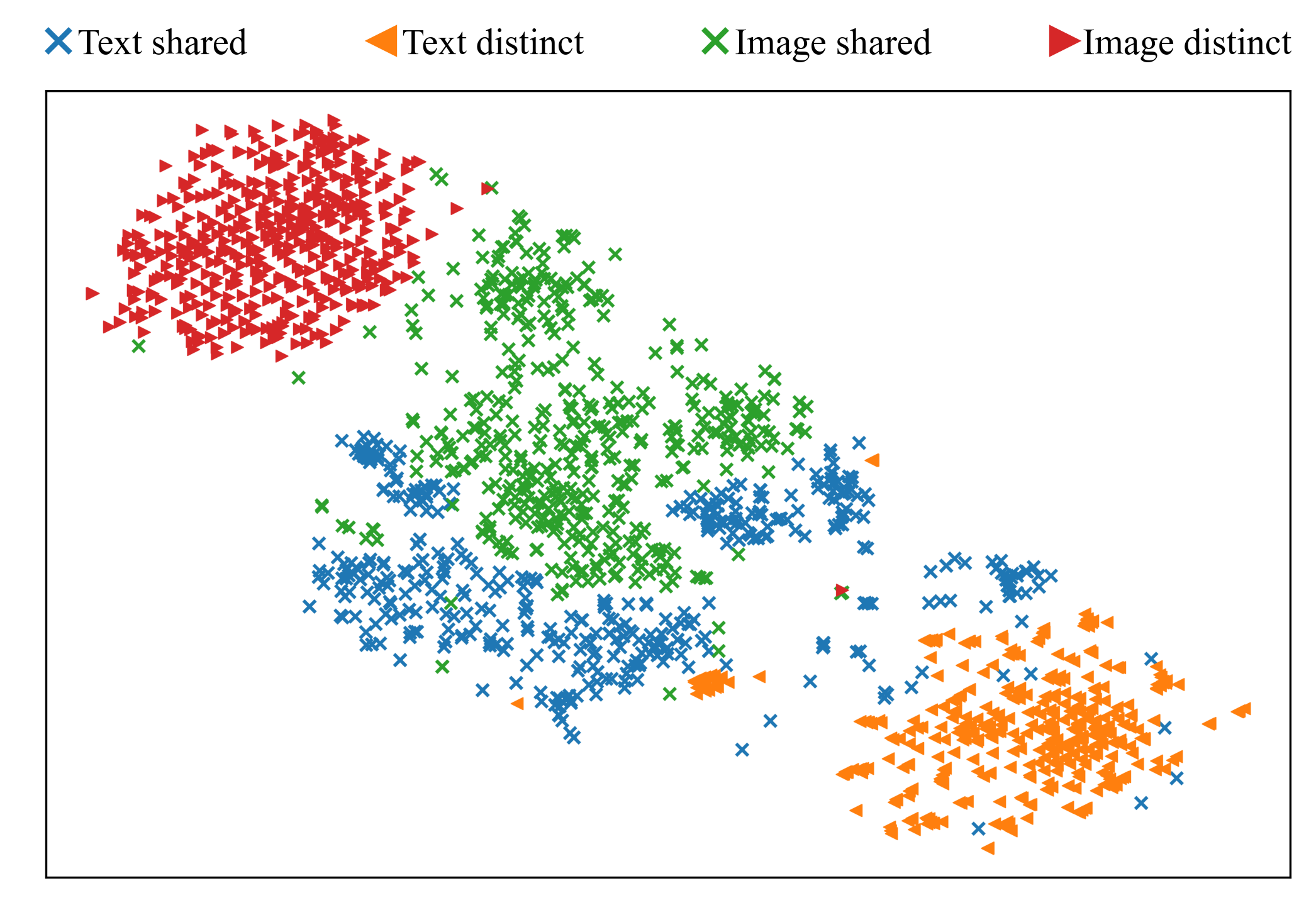}
    \caption{Joint t-SNE visualization of shared and
    modality-specific representations on the PU20
    test set.}
    \label{fig:pu20_role_tsne}
\end{figure}
\begin{figure}[t]
    \centering
    \includegraphics[width=\columnwidth]{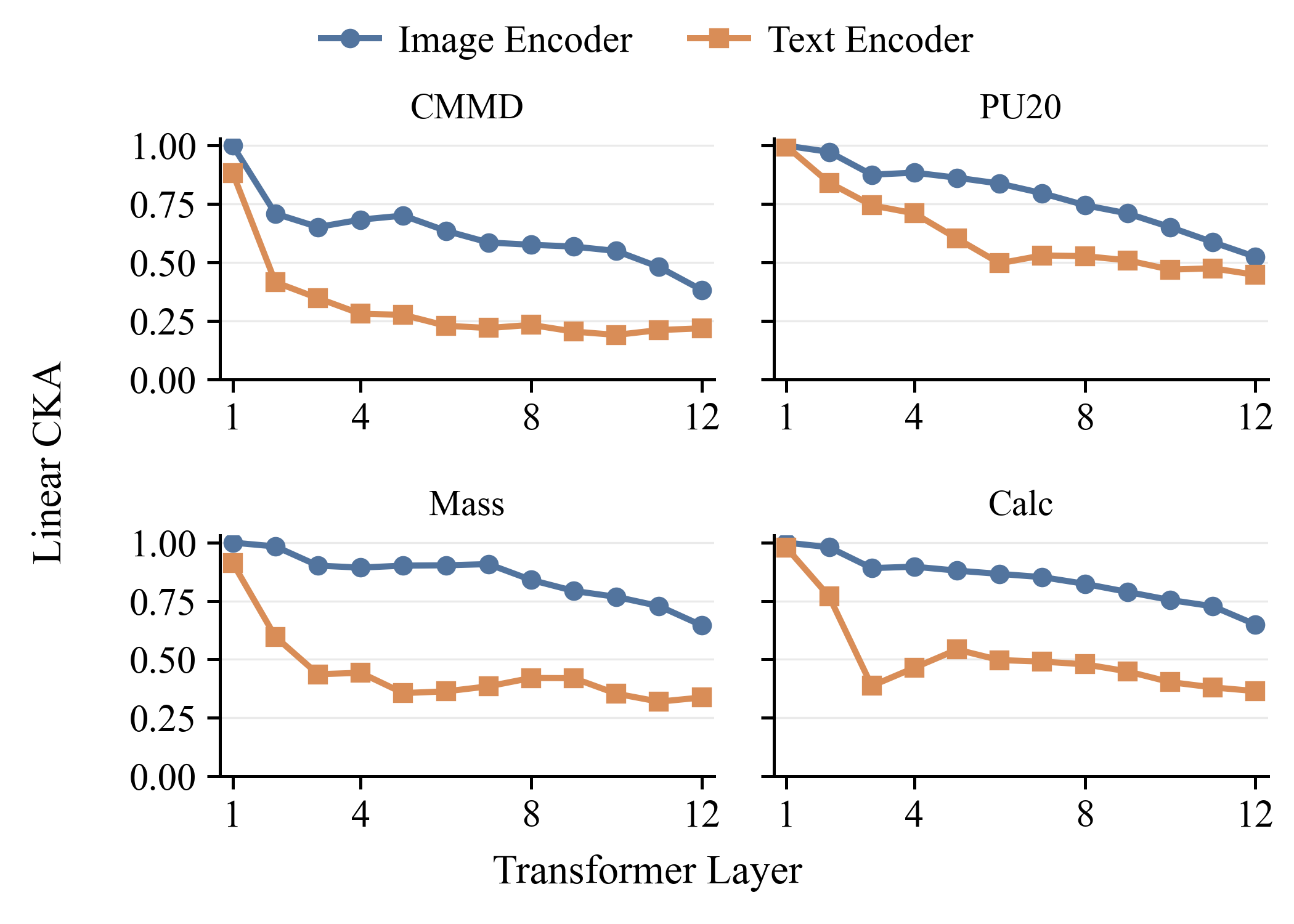}
    \caption{Layer-wise linear CKA between shared and
    modality-specific representations within the image
    and text encoders across four tasks. Blue and orange curves denote
    the image and text encoders, respectively.}
    \label{fig:role_depth_cka}
\end{figure}

\subsection{Analysis of Shared-Specific Representations}

Beyond classification performance, we employ t-distributed stochastic neighbor embedding (t-SNE)~\cite{vandermaaten2008tsne} and linear centered kernel alignment (CKA)~\cite{kornblith2019cka} to characterize the organization and layer-wise differentiation of shared and modality-specific representations.

Fig.~\ref{fig:pu20_role_tsne} jointly visualizes the four modality-role representations from the PU20 test set. The shared image and text representations exhibit partially overlapping distributions, whereas the modality-specific representations occupy relatively distinct regions. These distributions provide qualitative evidence of role-dependent representation organization.

To investigate representation differentiation throughout the encoding process, we compute linear CKA between the shared and modality-specific representations at each Transformer layer within each modality. As shown in Fig.~\ref{fig:role_depth_cka}, shared-specific similarity generally decreases with encoder depth across all four tasks. The text encoder tends to exhibit earlier differentiation, whereas the image encoder exhibits more gradual differentiation and retains higher similarity in deeper layers. The differentiation trajectories also vary across tasks and exhibit non-monotonic patterns across layers.

These modality- and depth-dependent differentiation patterns are consistent with the design of conditioning prompt generation on both modality and layer identity. Together with the ablations of conditioning factors and layer-wise prompt deployment, these findings support role-conditioned adaptation throughout the frozen encoders rather than restricting it to a particular encoding stage.
\section{Conclusion}
We introduce MedITRP, a role-conditioned prompt adaptation framework for adapting a frozen biomedical vision-language model to medical image-tabular classification. Its central idea is to preserve the clinical organization of heterogeneous metadata while forming disentangled cross-modal shared and modality-specific evidence throughout the encoder adaptation. To achieve this goal, MedITRP combines grouped structured captions with LLM-derived semantic grouping and learnable group tokens, role-conditioned layer-wise prompt generation via low-rank conditioning and multi-objective regularization, and shared-guided selective fusion for complementary evidence integration. Experiments on four medical image-tabular
tasks show that MedITRP achieves the best performance on
all four evaluated tasks among the evaluated unimodal and
multimodal methods. These findings highlight the value of incorporating shared-specific representation learning into encoder adaptation rather than relying solely on post-encoder feature decomposition.
\bibliographystyle{IEEEtran}
\bibliography{references}
\end{document}